\documentclass[preprint,12pt,authoryear]{elsarticle}
\usepackage[T1]{fontenc}
\usepackage{lmodern}
\usepackage{amsmath,amssymb}
\usepackage{graphicx}
\usepackage{array,calc,booktabs}
\usepackage[font=small,labelfont=bf,labelsep=period,skip=6pt]{caption}
\usepackage{xurl}
\usepackage[hidelinks,breaklinks=true]{hyperref}
\newcommand{\real}[1]{#1}

\makeatletter
\def\ps@pprintTitle{%
  \let\@oddhead\@empty\let\@evenhead\@empty
  \def\@oddfoot{\reset@font\hfil\thepage\hfil}\let\@evenfoot\@oddfoot}
\makeatother
\begin{document}
\begin{frontmatter}
\title{Seeing Hurricane Damage Before It Happens: Multimodal GeoAI for Street-Level Prediction and Visualization}
\author[a]{Yifan~Yang}
\author[a]{Lei~Zou\corref{cor1}}
\author[a]{Hao~Tian}
\author[b]{Wenjing~Gong}
\author[c]{Bing~Zhou}
\author[a]{Heng~Cai}
\author[d]{Zhengzhong~Tu}
\author[a]{Andrew~Klein}
\cortext[cor1]{Corresponding author.}
\affiliation[a]{organization={Department of Geography, Texas A\&M University}, city={College Station, TX}, country={USA}}
\affiliation[b]{organization={Department of Landscape Architecture and Urban Planning, Texas A\&M University}, city={College Station, TX}, country={USA}}
\affiliation[c]{organization={Department of Geography and Sustainability, University of Tennessee}, city={Knoxville, TN}, country={USA}}
\affiliation[d]{organization={Department of Computer Science and Engineering, Texas A\&M University}, city={College Station, TX}, country={USA}}
\begin{abstract}
Hurricane damage varies sharply between neighboring streets. Street-view research has focused on assessing damage after a disaster, while preparedness products such as Federal Emergency Management Agency (FEMA) flood maps say little about how damage will differ from street to street. We present a three-stage GeoAI framework that uses pre-disaster street-view imagery, 10-m AlphaEarth foundation-model embeddings, National Hurricane Center forecasts, and geospatial context to predict damage severity (Stage A), generate a severity-conditioned post-disaster image of each street (Stage B), and rank streets for inspection (Stage C). For Hurricane Milton (2,556 panorama pairs at Horseshoe Beach, Florida), the pre-event model reaches a macro-F1 of 0.599, which is 93\% of the 0.646 reached by the same classifier when it is given the post-disaster image. Its street-segment ranking correlates with observed damage at a Spearman $\rho$ of 0.79, whereas FEMA flood zones show no positive association ($\rho$ = $-$0.27; 95\% CI $-$0.57 to 0.06). For Hurricane Ian (4,078 samples across Lee County), pre-event models recover 86--93\% of the post-disaster model and rank spatial blocks at $\rho$ = 0.83, against 0.47 for flood zones. Rankings also transfer between hurricanes: a model trained only on Ian ranks Milton's streets at $\rho$ = 0.70--0.72 without any Milton label. Damage classes do not transfer directly, but labels from five inspected street segments or blocks raise macro-F1 from 0.32 to 0.46 for Milton and from 0.18 to 0.44 for Ian. Severity conditioning makes generated scenarios more consistent with the predicted damage while keeping the depicted street. Learned rankings thus supply the within-zone detail that flood maps lack.
\end{abstract}
\end{frontmatter}

\section{Introduction}\label{sec:1}

Hurricanes are among the most destructive hazards in the United States, causing extensive damage to buildings, infrastructure, and communities \citep{beven2025,hagen2026}. A large body of research has assessed hurricane damage from satellite and aerial imagery, social media, and street-level imagery \citep{gupta2019,kryvasheyeu2016,zhai2020,zhou2026}. Most of these studies are retrospective: they characterize damage that has already occurred. They support response and recovery but cannot inform preparation, when no post-disaster observation exists. Disaster management also needs proactive preparedness, in which potential damage is assessed before a storm arrives and protective actions are planned in advance \citep{lindell2012,highfield2014}.

Preparedness decisions, such as where to pre-position inspection crews and which routes to clear first, require information about local impacts before landfall. Two conventional products provide part of it. National Hurricane Center (NHC) forecasts describe the track, wind field, and potential surge at community to regional scales. Federal Emergency Management Agency (FEMA) flood-hazard maps, the pre-event reference that emergency managers and residents consult most often, delineate the 1\% annual-chance floodplain for insurance and land-use regulation \citep{blessing2017}. The maps omit rainfall-driven and compound flooding, and a large share of flood losses occurs outside the mapped floodplain \citep{blessing2017,wing2018}. Neither product is designed to indicate which streets are likely to be damaged, or how severely.

Emerging data sources can help fill this gap. Hurricane impacts vary over short distances: within one coastal town, one street may lose most of its tree canopy and several homes while the next sees little more than scattered debris \citep{zhai2020,yang2025hyperlocal}. Street-view imagery captures these ground-level differences by recording facades, roadside vegetation, and utility poles that overhead sensors miss \citep{biljecki2021,kang2020}. Post-disaster street views have been used to classify hurricane damage \citep{zhai2020,li2025,yang2025hyperlocal}, but street views captured before a storm have rarely been used to anticipate it. Geospatial foundation models add an overhead view: AlphaEarth Foundations compresses multi-sensor Earth observation into annual 10-m embeddings with global coverage \citep{brown2025}. To our knowledge, no study has compared these sources for predicting street-level damage, measured how close a pre-event system comes to an observer of the actual outcome, or tested such predictions against the flood maps that preparedness practice relies on.

Anticipated damage must also be communicated to the people who act on it. How people perceive a threat shapes whether they take protective action \citep{lindell2012,kellens2013}, and forecast products are often interpreted in ways their producers did not intend \citep{morss2016}. Realistic visualizations of familiar places have been used to communicate hazard and climate risk \citep{sheppard2005,macchione2019}, and generative models can now render flooding on a photograph of a resident's own street \citep{schmidt2022}. Such an image supports risk communication only if it depicts the predicted severity faithfully, a property that generative studies have rarely measured.

This study develops a GeoAI framework that integrates multimodal pre-disaster information with machine learning and generative AI. Its three stages (Fig.~\ref{fig:2}) predict the location and severity of street-level damage before landfall (Stage A), generate severity-conditioned street-view images of potential post-disaster conditions (Stage B), and integrate the predictions and images into risk maps that are benchmarked against FEMA flood zones (Stage C). We developed the framework on Hurricane Milton in Horseshoe Beach, Florida, and replicated it on Hurricane Ian across Lee County, Florida, using an independently collected dataset. Four research questions guide the investigation. \textbf{RQ1 (Stage A):} To what extent can pre-hurricane information predict street-level damage? \textbf{RQ2 (Stage A):} How do different pre-hurricane data sources contribute to the prediction, and does their contribution hold across hurricanes? \textbf{RQ3 (Stage B):} Can severity-conditioned generation produce post-disaster scenarios that preserve the depicted street and convey the predicted severity? \textbf{RQ4 (Stage C):} How well do the resulting street-level rankings prioritize streets for inspection, compared with FEMA flood zones and forecast products?

The study makes three contributions. First, it provides a spatially grouped comparison of four pre-event sources for street-level damage prediction, with a coordinates-only baseline, region-blocked validation, and cross-hurricane transfer that separate learned signal from spatial interpolation. Second, it shows where flood zones fall short as a guide to street-level damage and how learned rankings supply the missing detail, across two hurricanes of contrasting extent. Third, it couples prediction with severity-conditioned scenario generation and separates predictor error from conditioning error, so that each stage can be improved separately.

\section{Related Work}\label{sec:2}

\subsection{Street-level disaster damage assessment and prediction}\label{sec:2.1}

Street-view imagery is widely used in urban analytics to measure the physical environment \citep{zhangf2018,kang2020,biljecki2021}, and crowdsourced platforms such as Mapillary have broadened its availability \citep{neuhold2017,mahabir2020}. In disaster research, \citet{zhai2020} showed that Google Street View supports damage assessment after Hurricane Michael. Later studies combined street views with building attributes and wind speed \citep{zhangx2026}, with satellite imagery \citep{li2025}, and with pre-disaster street views of the same place \citep{yang2025hyperlocal}. Vision-language models and multi-agent pipelines extend the assessment to several damage dimensions and to conflicting evidence across views \citep{yang2025ica,yang2026rapidmap,yang2026disagree,yang2026rapid,yang2026arbiter}. All of these studies assess damage that has already been observed, and pre-disaster imagery serves mainly as a reference for change detection.

Before an event, damage is anticipated through hazard products and loss models, which frame risk as a function of hazard, exposure, and vulnerability \citep{cutter2003,highfield2014}. NHC products drive evacuation and protective-action decisions \citep{morss2016,nhc2024}, and Hazus combines them with structure inventories through damage functions \citep{vickery2006,fema2022}. Their native resolution, from kilometers to tens of kilometers, is coarse relative to the variation between adjacent streets. The FEMA National Flood Hazard Layer (NFHL) delineates Special Flood Hazard Areas (SFHA) subject to the 1\% annual-chance flood and distinguishes coastal zones with wave action (VE) from those without (AE) and from lower-hazard areas (X) \citep{fema2023}. Used as loss predictors, the maps have known limitations: many delineations are outdated, and pluvial and compound flooding are omitted \citep{wing2018,pralle2019}. Property-level flood models address part of this problem \citep{bates2021,wing2022} but still describe a single process, whereas hurricane damage also reflects wind, treefall, debris, and the construction standards that the maps induce \citep{xian2015}. Our study narrows this gap by predicting damage from pre-event imagery at the street level and by testing the predictions directly against flood zones and forecasts.

\subsection{GeoAI for disaster damage assessment and prediction}\label{sec:2.2}

GeoAI couples spatially explicit artificial intelligence with geographic data and knowledge \citep{janowicz2020}. Most disaster applications concentrate on the response phase \citep{sun2020}, with building damage classification from paired satellite images as the standard task \citep{gupta2019}. Pre-event prediction is less common and has targeted aggregate impacts, such as power outages \citep{guikema2014} and debris volumes \citep{kim2026}.

Geospatial foundation models (GeoFMs) offer another route to prediction. Pretrained on large volumes of unlabeled Earth observation data, they produce general-purpose representations that can be adapted to new tasks with few labels \citep{mai2024}. Examples include SatMAE \citep{cong2022}, the Prithvi family \citep{jakubik2023,szwarcman2024}, and AlphaEarth Foundations \citep{brown2025}. Disaster applications of GeoFMs have so far mapped events after they occur, with mixed benefit for building damage \citep{dietrich2026}. Whether an embedding computed before an event carries a signal of street-scale damage remains unexamined. We test this directly, comparing the pre-event AlphaEarth embedding with a ground-level photograph of the same place and measuring whether its signal carries over to unsurveyed areas and to another hurricane.

\subsection{Generative AI for disaster scenario visualization}\label{sec:2.3}

Diffusion models dominate image synthesis \citep{ho2020,rombach2022}, and editors such as InstructPix2Pix \citep{brooks2023} and ControlNet \citep{zhangl2023} transform an input image according to an instruction or structural condition while preserving its layout. In disaster research, generative models have served data synthesis, as in DisasterGAN \citep{rui2021}, and communication, as in ClimateGAN, which renders flooding on street-level photographs of a chosen address \citep{luccioni2021,schmidt2022}. Closest to our setting, \citet{yang2026s2s} synthesized post-disaster street views from post-event satellite imagery, a design that depends on post-event observation.

Three gaps separate these studies from preparedness. The depicted hazard is fixed or chosen by the user, so no image reflects a prediction for that place. Most systems depict flooding alone, whereas street-level hurricane damage also involves treefall, debris, and structural failure. Evaluation centers on realism, although images intended for communication must also show the right amount of damage \citep{sheppard2005}. Our Stage B addresses these gaps by conditioning generation on the severity predicted for each street and by scoring the result with a classifier trained on real images, following the logic of the Classification Accuracy Score \citep{ravuri2019}.

\section{Study Area and Data}\label{sec:3}

\subsection{Two hurricane case studies}\label{sec:3.1}

\begin{figure}[!tbp]
\centering
\includegraphics[width=\linewidth,height=0.5\textheight,keepaspectratio]{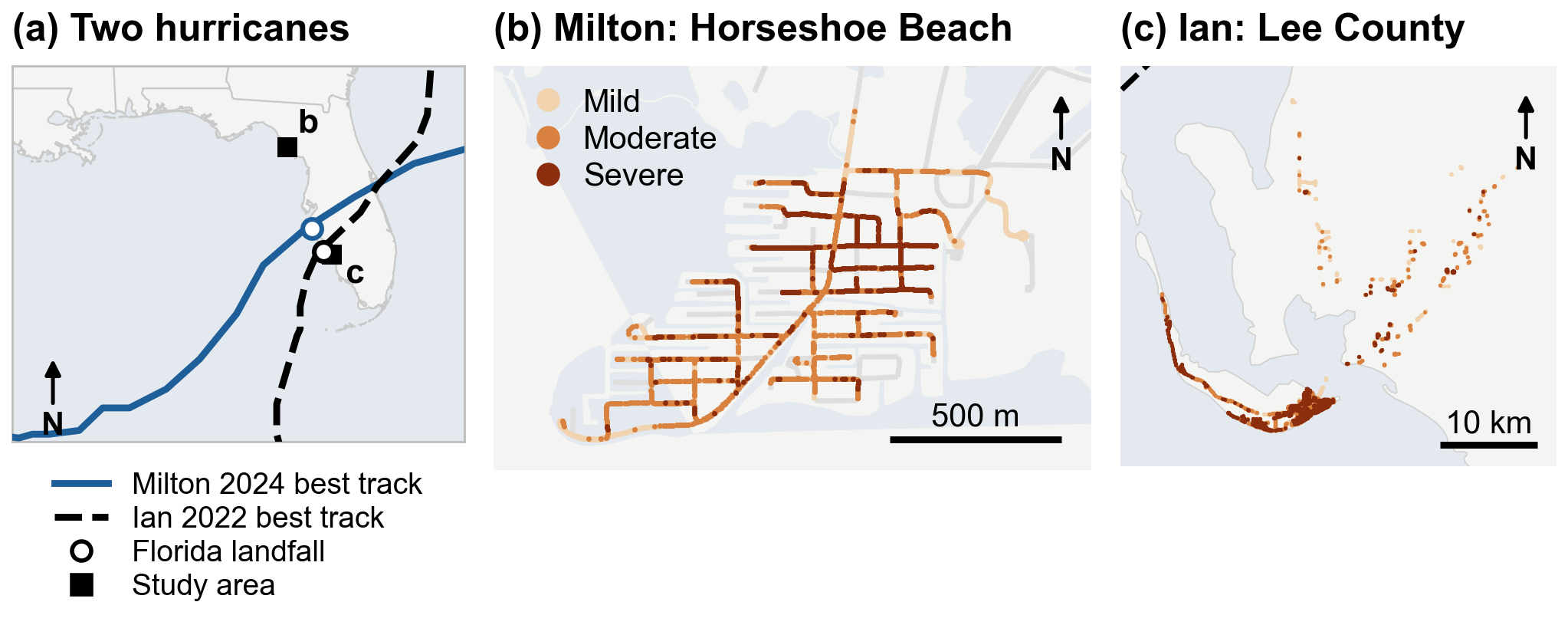}
\caption{Study areas. (a) Best tracks of Hurricanes Milton and Ian, with their Florida landfalls (circles) and the two study areas (squares); Milton made landfall about 250 km south-southeast of Horseshoe Beach. (b) Horseshoe Beach and (c) Lee County sampling points colored by observed damage severity.}\label{fig:1}
\end{figure}

We study two hurricanes in Florida: Hurricane Milton (2024) at Horseshoe Beach and Hurricane Ian (2022) across Lee County (Fig.~\ref{fig:1}). The two cases differ in extent, imagery, and validation unit, and Table~\ref{tab:1} lists the data used for each.

The Hurricane Milton (AL142024) case covers Horseshoe Beach, a 1.4 km $\times$ 1.0 km Gulf Coast town in Dixie County. Milton made landfall near Siesta Key on the evening of 9 October 2024 \citep{beven2025}, about 250 km south-southeast of the town. Horseshoe Beach was also struck by Hurricane Idalia on 30 August 2023 and by Hurricane Helene on 26 September 2024 \citep{cangialosi2026,hagen2026}, and the street-view record spans all three storms (Section~\ref{sec:3.2}). Following \citet{yang2025hyperlocal}, we use Milton to name the post-event observation and not to assign cause.

The Hurricane Ian (AL092022) case spans Lee County ($\approx$ 37 $\times$ 34 km), from the barrier islands, where Ian made landfall on 28 September 2022, to inland neighborhoods. All three stages of the framework are evaluated on Milton; Stages A and C are evaluated on Ian, which lacks co-located image pairs.

\subsection{Data sources}\label{sec:3.2}

\textbf{Street-view imagery and labels.} The Milton dataset extends that of \citet{yang2025hyperlocal} to 2,556 co-located Mapillary panorama pairs, captured on 29 August 2023 and 17 October 2024 at the same location and heading. Annotators compared the two images of each pair and assigned one of three severity classes (Mild, Moderate, or Severe) from fallen trees, building debris, damaged infrastructure, and inundated roads; Krippendorff's $\alpha$ was 0.79 on the original 2,249 pairs \citep{krippendorff2018}. Because the first capture precedes Idalia by one day, the labels describe the street condition found after Milton relative to August 2023, which includes damage from Idalia and Helene. For Ian, we used the CVIAN dataset \citep{li2025}, which contains 4,078 post-disaster street-view samples with labels mapped to the same three classes. A search of Mapillary within 50 m of each sample found pre-landfall images for 886 of them (21.7\%).

\textbf{Pre-event predictors.} Three further sources describe each location before the event. Hazard features come from the archived NHC advisories: forecast tracks and cones, wind radii, wind-speed probabilities, and storm surge products. Context features describe nearby structures, elevation, tree canopy, land cover, and distances to coastline, water, and major roads. AlphaEarth embeddings \citep{brown2025} were sampled for the last complete year before each event, 2023 for Milton and 2021 for Ian, as two 64-dimensional vectors: the 10-m pixel containing the point and the mean within a 30-m radius. Appendix A documents the annotation protocol, the image matching, and the processing of each source.

\textbf{Validation and ranking units.} In Horseshoe Beach, each sample is assigned to its nearest OpenStreetMap street segment, the unit to which inspection crews can be dispatched. In Lee County, where samples are scattered, they are assigned to 0.005$^{\circ}$ ($\approx$ 500 m) grid blocks. Units with fewer than five samples are excluded from ranking, which leaves 40 segments and 166 blocks.

\begin{table}[!tbp]
\centering\footnotesize\setlength{\tabcolsep}{4pt}
\caption{Data sources for the two hurricane cases. NSI, National Structure Inventory; NLCD, National Land Cover Database; NFHL, National Flood Hazard Layer.}\label{tab:1}
\begin{tabular}{@{}
  >{\raggedright\arraybackslash}p{(\linewidth - 8\tabcolsep) * \real{0.1600}}
  >{\raggedright\arraybackslash}p{(\linewidth - 8\tabcolsep) * \real{0.2250}}
  >{\raggedright\arraybackslash}p{(\linewidth - 8\tabcolsep) * \real{0.2300}}
  >{\raggedright\arraybackslash}p{(\linewidth - 8\tabcolsep) * \real{0.1850}}
  >{\raggedright\arraybackslash}p{(\linewidth - 8\tabcolsep) * \real{0.2000}}@{}}
\toprule
\textbf{Data} & \textbf{Source} & \textbf{Format and resolution} & \textbf{Hurricane Milton (2024)} & \textbf{Hurricane Ian (2022)} \\
\midrule
Street-view imagery & Milton: Mapillary, captured by Site Tour 360 \citep{yang2025hyperlocal}. Ian: CVIAN \citep{li2025} and Mapillary & Milton: panoramas, 1024 $\times$ 512 px. Ian: street-level images & 2,556 pre/post pairs; pre 29 Aug 2023, post 17 Oct 2024 & 4,078 post-event images; 886 matched pre-event images captured before 28 Sep 2022 \\
Severity labels & Human annotation \citep{yang2025hyperlocal,li2025} & Three classes: Mild / Moderate / Severe & 657 / 1,196 / 703 & 1,394 / 1,522 / 1,162 \\
Foundation-model embedding & AlphaEarth Foundations annual embeddings \citep{brown2025} & 64-dimensional vectors, 10 m & 2023 composite & 2021 composite \\
Hazard forecasts & NHC advisory archive \citep{nhc2024} & Forecast tracks, cones, and wind radii (vector); wind-speed probability grids, 5 km; surge rasters & AL142024 advisories & AL092022 advisories \\
Geospatial context & NSI \citep{usace2024}; USGS 3DEP; NLCD 2023; OpenStreetMap & Structure points; elevation and land-cover rasters; coastline, water, and road vectors & All layers & All layers; NLCD only in the all-source model of Table~\ref{tab:3} \\
FEMA flood zones (benchmark) & NFHL \citep{fema2023} & Zone polygons & 77.0\% AE, 22.8\% VE, 0.2\% X & 91.8\% AE; remainder VE, X, and open water \\
\bottomrule
\end{tabular}
\end{table}

\subsection{FEMA flood zones and the data-use boundary}\label{sec:3.3}

We assigned each sample to its NFHL zone and ordered the zones into four tiers (X minimal hazard, X 0.2\% annual chance, AE, and VE), along with a binary SFHA flag. In Horseshoe Beach, 77.0\% of samples fall in zone AE, 22.8\% in VE, and 0.2\% in X, so 99.8\% lie inside the SFHA. Across Lee County, 91.8\% fall in AE, with the remainder in VE, the X zones, and open water. Flood zones serve as a benchmark rather than as model inputs, except in one augmentation test (Section~\ref{sec:4.4}).

The framework learns from past disasters, so post-disaster images and labels supervise training, while inference uses pre-event information only (Table~\ref{tab:A1}). The archived hazard features pool every advisory of a storm, including some issued after landfall. Appendix B repeats the analysis with advisories restricted by issue time and shows that the results hold with forecasts issued before landfall.

\section{Methodology}\label{sec:4}

\subsection{Framework overview}\label{sec:4.1}

\begin{figure}[!tbp]
\centering
\includegraphics[width=\linewidth,height=0.5\textheight,keepaspectratio]{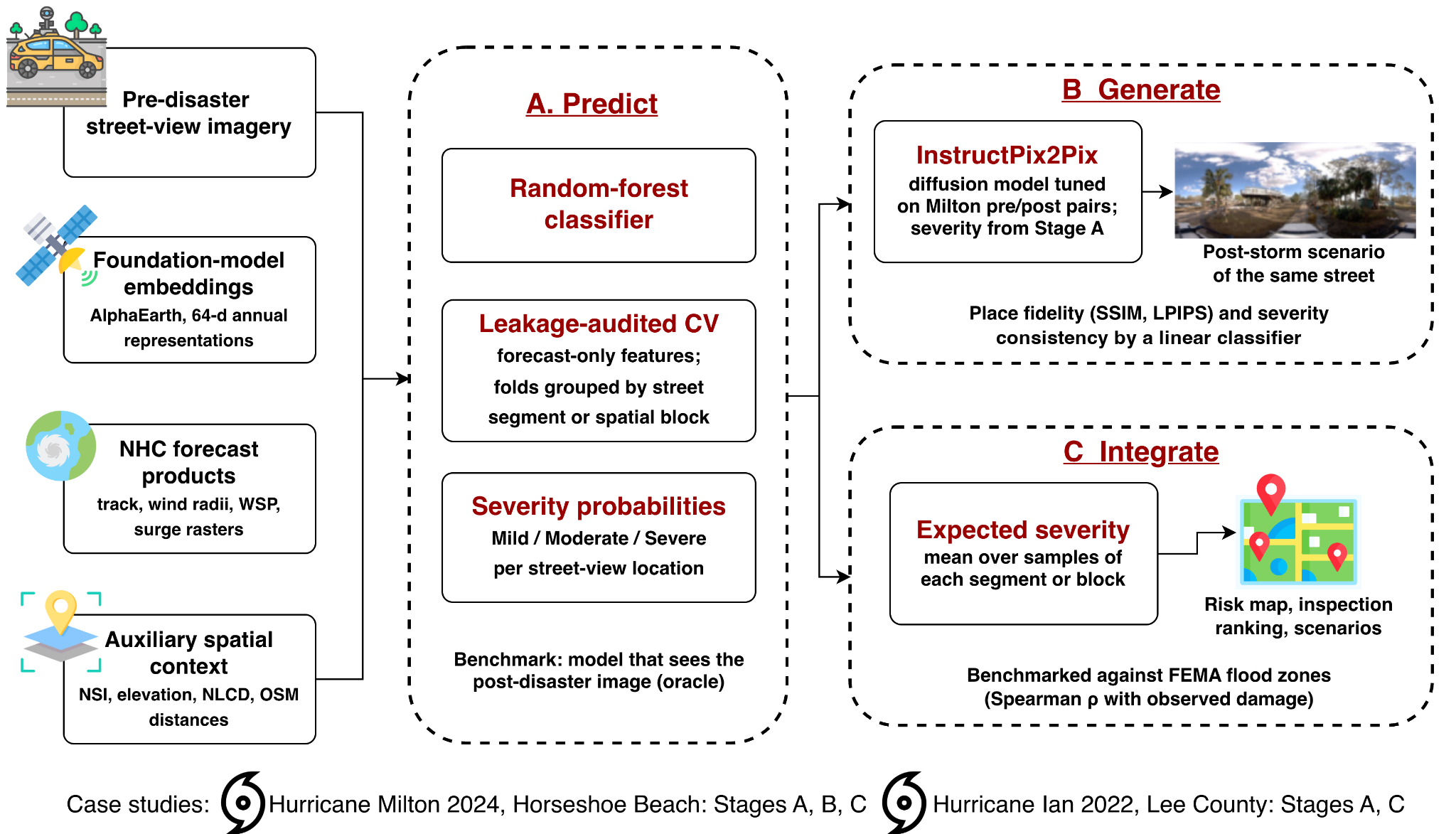}
\caption{The predict--generate--integrate framework. Four families of pre-event inputs (left) feed Stage A, a random-forest classifier validated under spatially grouped cross-validation and compared with a model that sees the post-disaster image. Its severity probabilities drive Stage B (InstructPix2Pix, generating a post-storm scenario of the same street) and Stage C (expected severity per segment or block, benchmarked against FEMA flood zones). Forecast inputs pool the advisories of each storm; Appendix B reports results by lead time. Stage B is evaluated on Milton only.}\label{fig:2}
\end{figure}

Fig.~\ref{fig:2} summarizes the framework. For each sample $i$, the pre-event feature vector $\mathbf{x}_i=[\mathbf{z}_i^{\mathrm{SV}},\mathbf{z}_i^{\mathrm{AE}},\mathbf{h}_i,\mathbf{c}_i]$ concatenates street-view features $\mathbf{z}_i^{\mathrm{SV}}$, AlphaEarth features $\mathbf{z}_i^{\mathrm{AE}}$, hazard features $\mathbf{h}_i$, and context features $\mathbf{c}_i$. Stage A estimates the probability of each severity class:

\begin{equation}\label{eq:1}
\hat{\mathbf{p}}_i = f(\mathbf{x}_i)
\end{equation}

\noindent where $f$ is a classifier trained on labeled outcomes and $\hat{\mathbf{p}}_i=(\hat{p}_{i0},\hat{p}_{i1},\hat{p}_{i2})$ is the vector of predicted probabilities for the classes $c$ = 0 (Mild), 1 (Moderate), and 2 (Severe). The observed class of sample $i$ is denoted $y_i$. Stage B produces a scenario image from the pre-disaster panorama and an instruction selected by the predicted class:

\begin{equation}\label{eq:2}
\hat{I}_i^{\mathrm{post}} = G\bigl(I_i^{\mathrm{pre}},\, \pi(\hat{y}_i)\bigr), \qquad \hat{y}_i = \arg\max_{c}\, \hat{p}_{ic}
\end{equation}

\noindent where $I_i^{\mathrm{pre}}$ is the observed pre-disaster panorama, $\hat{I}_i^{\mathrm{post}}$ is the generated post-disaster image, $G$ is the diffusion model, $\hat{y}_i$ is the class with the highest predicted probability, and $\pi(\cdot)$ maps a class to its text instruction. Stage C aggregates the class probabilities to street segments or blocks, ranks them for inspection, and attaches each street's scenario. Because Ian lacks co-located image pairs, Stage B was evaluated on Milton only.

\subsection{Stage A: predicting damage severity}\label{sec:4.2}

Street-view features are frozen embeddings from DINOv2 ViT-B/14, a self-supervised vision transformer \citep{oquab2024}; the class token and mean patch token form a 1,536-dimensional vector. Handcrafted features serve as a simple image baseline: color and gray-level histograms, summary statistics of color and image gradients, color means over a 4 $\times$ 4 grid, and a down-sampled grayscale thumbnail.

Feature families are fused by concatenation. We compared class-balanced logistic regression and random forests \citep{breiman2001,pedregosa2011} on feature sets ranging from single sources to all sources, with hyperparameters fixed in advance (Appendix C). Concatenation lengthens the input but has little effect on the size of a random forest: each split considers a random subset of the features, and tree depth is limited by the number of samples and the minimum leaf size. Performance is summarized by macro-F1, the unweighted mean of the three per-class F1 scores, and by balanced accuracy.

Two references frame the results. The \emph{oracle} is the same classifier trained on DINOv2 features of the post-disaster image. It uses that image alone because it stands for what an observer can see after the event; adding AlphaEarth or context features would mix pre-event prediction into the reference against which prediction is measured. The oracle is therefore a reference point and not a strict upper bound. A \emph{retrieval baseline} assigns each sample the majority label of its three nearest neighbors in the pre-disaster image embedding space. To check that the oracle does not depend on one frozen backbone, we also fine-tuned a ResNet-50 \citep{he2016} on the post-disaster images. We chose it because it is a widely used convolutional baseline that differs from DINOv2 in both architecture and training.

To examine damage types, we derived seven weak labels from the annotators' scene descriptions with keyword rules and compared the out-of-fold (OOF) ROC-AUC of street-view and AlphaEarth predictors. Feature contributions were measured by family-wise permutation importance \citep{fisher2019}: all columns of a family are permuted jointly, and the drop in macro-F1 is recorded.

\subsection{Stage B: generating severity-conditioned scenarios}\label{sec:4.3}

Stage B fine-tunes InstructPix2Pix \citep{brooks2023} on 1,789 Milton training pairs. Because Milton's forecast is nearly constant across the town, the storm enters as a global instruction. The unconditioned variant uses one instruction describing Milton's forecast conditions. The severity-conditioned variant uses three instructions that differ only in a severity clause (e.g., ``with MILD damage: vegetation and buildings mostly intact, scattered small debris only, roads passable''). During training, the instruction is indexed by the true label; at deployment, it is indexed by the OOF Stage A prediction, so generation uses only pre-event inputs. A true-severity variant reads the post-event label and serves as a reference. Appendix C lists the training and sampling settings.

We compared each generated image with the observed post-disaster image on a held-out test split of 384 samples. Two existing photographs provide reference points that involve no generation: the pre-disaster image itself, which represents no change, and the observed post-disaster image of the most similar pre-disaster scene on another street segment, which represents retrieval without learning. Place fidelity was measured with learned perceptual image patch similarity \citep[LPIPS;][]{zhangr2018} and the structural similarity index \citep[SSIM;][]{wang2004}. \emph{Severity consistency} is the macro-F1 obtained when a linear classifier, trained on frozen DINOv2 features of real post-disaster images, predicts the severity of each candidate image. The fine-tuned ResNet-50 served as a second, independent classifier.

\subsection{Stage C: integration and benchmarking against flood maps}\label{sec:4.4}

Stage C converts OOF class probabilities into an expected severity for each unit:

\begin{equation}\label{eq:3}
\hat{r}_k = \frac{1}{|S_k|}\sum_{i \in S_k}\sum_{c=0}^{2} c\,\hat{p}_{ic}
\end{equation}

\noindent where $k$ indexes a unit (a street segment or a block), $S_k$ is the set of samples in unit $k$, $|S_k|$ is their number, $c$ is the class code defined above, $\hat{p}_{ic}$ is the predicted probability that sample $i$ belongs to class $c$, and $\hat{r}_k$ is the resulting expected severity on a 0--2 scale. Rankings by $\hat{r}_k$ were scored against observed mean severity with the Spearman rank correlation $\rho$, top-$k$ hit rates, and the Jaccard index of the top-20\% hotspot sets. Model rankings were compared with two terrain heuristics (low elevation and low foundation height) and with the FEMA map read in the two ways practitioners use it: the share of a unit's samples inside the SFHA and its mean zone tier (X minimal = 0, X 0.2\% = 1, AE = 2, VE = 3). An augmentation test appended the zone tier and SFHA flag to each feature set to measure what the map adds to the other sources. This benchmark does not use the street-view features, so its model rows were re-estimated from AlphaEarth, hazard, and context features under the same folds.

Uncertainty in $\rho$ is reported as a 95\% bootstrap interval from 5,000 resamples of units. Neighboring units tend to have similar damage, so resampling them one at a time can make intervals too narrow. We therefore repeated the main comparisons with a spatial block bootstrap, which groups the units into ten contiguous blocks and resamples whole blocks, so that neighboring units enter or leave each resample together.

\subsection{Validation design}\label{sec:4.5}

\textbf{Within-hurricane evaluation.} Each hurricane is modeled separately in the main experiments: models for Milton are trained and tested on Milton samples, and models for Ian on Ian samples. We used five-fold grouped cross-validation \citep{roberts2017,meyer2021}, with samples grouped by street segment for Milton (45 segments) and by 0.005$^{\circ}$ block for Ian, so that no unit spans training and test folds. Retrospective best-track variables are excluded from the model inputs by an automated test. We report macro-F1 as the fold mean $\pm$ standard deviation and compute rankings from the pooled OOF predictions.

\textbf{Ian comparisons with the post-disaster image.} Ian was compared with its post-disaster model in two ways. The first uses CVIAN's published spatial-block split (3,253 training and 415 test samples) and the recovery ratio

\begin{equation}\label{eq:4}
R = \mathrm{F1}_{\mathrm{pre}} / \mathrm{F1}_{\mathrm{post}}
\end{equation}

\noindent where $\mathrm{F1}_{\mathrm{pre}}$ is the macro-F1 of the pre-event AlphaEarth model, $\mathrm{F1}_{\mathrm{post}}$ is that of the post-disaster street-view model, and $R$ is the share of the latter that the former recovers. The second applies the Milton protocol to the 886 samples with pre-event Mapillary imagery, including an oracle fitted on the same folds. Because Mapillary coverage favors lightly damaged areas, these predictions were also reweighted to the label distribution of the full dataset.

\textbf{New areas and new hurricanes.} Three further tests use AlphaEarth features, which are available for both hurricanes. A coordinates-only baseline, a random forest on longitude and latitude, measures how much of the result location alone can explain. Region-blocked cross-validation divides the units into five contiguous regions, predicts each region from the other four, and drops training samples within 60 m of any test sample. Cross-hurricane transfer trains on all Ian samples and predicts Milton, and the reverse, without any label from the target hurricane.

\textbf{Transfer with a few local labels.} Deployment after a new landfall rarely starts and ends without labels, because the first crews report what they find. We therefore drew 2, 5, 10, or 20 units of the target hurricane at random, treated them as inspected, and tested on all other units at least 60 m away, over 20 random draws. Three uses of the inspected units were compared: (i) keep the ranking of the model trained on the other hurricane and assign classes by rank so that the class shares match those in the inspected units; (ii) retrain on both hurricanes; and (iii) train on the inspected units alone. Settings were fixed before any result was seen.

\section{Results}\label{sec:5}

\subsection{Stage A: pre-event information recovers most of the observable damage signal}\label{sec:5.1}

For Milton, the combined pre-event model reaches a macro-F1 of 0.599, which is 93\% of the post-disaster oracle (0.646; Table~\ref{tab:2}). The oracle itself is limited: with the outcome in view, it reaches an F1 of only 0.48 for Mild against 0.79 for Severe, and a ResNet-50 fine-tuned on post-disaster images reaches only 0.659 on the held-out test split. We therefore report each pre-event model as a share of the oracle alongside its absolute macro-F1.

\begin{table}[!tbp]
\centering\footnotesize\setlength{\tabcolsep}{4pt}
\caption{Milton severity classification under five-fold cross-validation grouped by street segment. Macro-F1 is the fold mean $\pm$ standard deviation; per-class F1 is pooled out-of-fold. All models are random forests except the retrieval baseline. Share of oracle is the ratio of each macro-F1 to that of the oracle.}\label{tab:2}
\begin{tabular}{@{}
  >{\raggedright\arraybackslash}p{(\linewidth - 10\tabcolsep) * \real{0.2300}}
  >{\raggedright\arraybackslash}p{(\linewidth - 10\tabcolsep) * \real{0.0850}}
  >{\raggedright\arraybackslash}p{(\linewidth - 10\tabcolsep) * \real{0.1850}}
  >{\raggedright\arraybackslash}p{(\linewidth - 10\tabcolsep) * \real{0.1050}}
  >{\raggedright\arraybackslash}p{(\linewidth - 10\tabcolsep) * \real{0.1650}}
  >{\raggedright\arraybackslash}p{(\linewidth - 10\tabcolsep) * \real{0.2300}}@{}}
\toprule
\textbf{Feature set} & \textbf{Model} & \textbf{Macro-F1} & \textbf{Share of oracle} & \textbf{Balanced accuracy} & \textbf{F1 Mild / Moderate / Severe} \\
\midrule
Hazard forecast only & RF & 0.305 $\pm$ 0.052 & 47\% & 0.325 & 0.27 / 0.39 / 0.27 \\
Handcrafted street-view features & RF & 0.502 $\pm$ 0.090 & 78\% & 0.504 & 0.49 / 0.61 / 0.48 \\
Retrieval on pre-disaster image embeddings & 3-NN & 0.563 (OOF) & 87\% & 0.552 & 0.53 / 0.62 / 0.54 \\
Deep pre-disaster street view (DINOv2) & RF & 0.564 $\pm$ 0.121 & 87\% & 0.554 & 0.54 / 0.68 / 0.56 \\
Street view + context + hazard & RF & 0.569 $\pm$ 0.110 & 88\% & 0.560 & 0.54 / 0.68 / 0.57 \\
AlphaEarth embedding only (10 m, 2023) & RF & 0.597 $\pm$ 0.073 & 92\% & 0.585 & 0.55 / 0.69 / 0.65 \\
All pre-event sources + AlphaEarth & RF & 0.599 $\pm$ 0.110 & 93\% & 0.584 & 0.57 / 0.71 / 0.62 \\
Oracle: deep post-disaster street view & RF & 0.646 $\pm$ 0.095 & 100\% & 0.634 & 0.48 / 0.74 / 0.79 \\
\bottomrule
\end{tabular}
\end{table}

Three patterns stand out. First, the 10-m AlphaEarth embedding is the strongest single source. With 128 features it reaches 0.597, above the 1,536-dimensional street-view features (0.564) and close to the concatenation of all sources (0.599), so its result does not come from a longer input. Its margin over the street view lies within fold-to-fold variation and is largest for the Severe class (F1 of 0.65 versus 0.56). Second, among ground-level inputs, DINOv2 features outperform handcrafted color and texture features by about six points, and the retrieval baseline nearly matches the trained street-view classifier (0.563 versus 0.564). Third, forecasts carry little signal within the town (0.305), because a 1.4-km town receives nearly the same forecast everywhere. This holds at every lead time from landfall to 96 h (Appendix B).

\begin{figure}[!tbp]
\centering
\includegraphics[width=\linewidth,height=0.5\textheight,keepaspectratio]{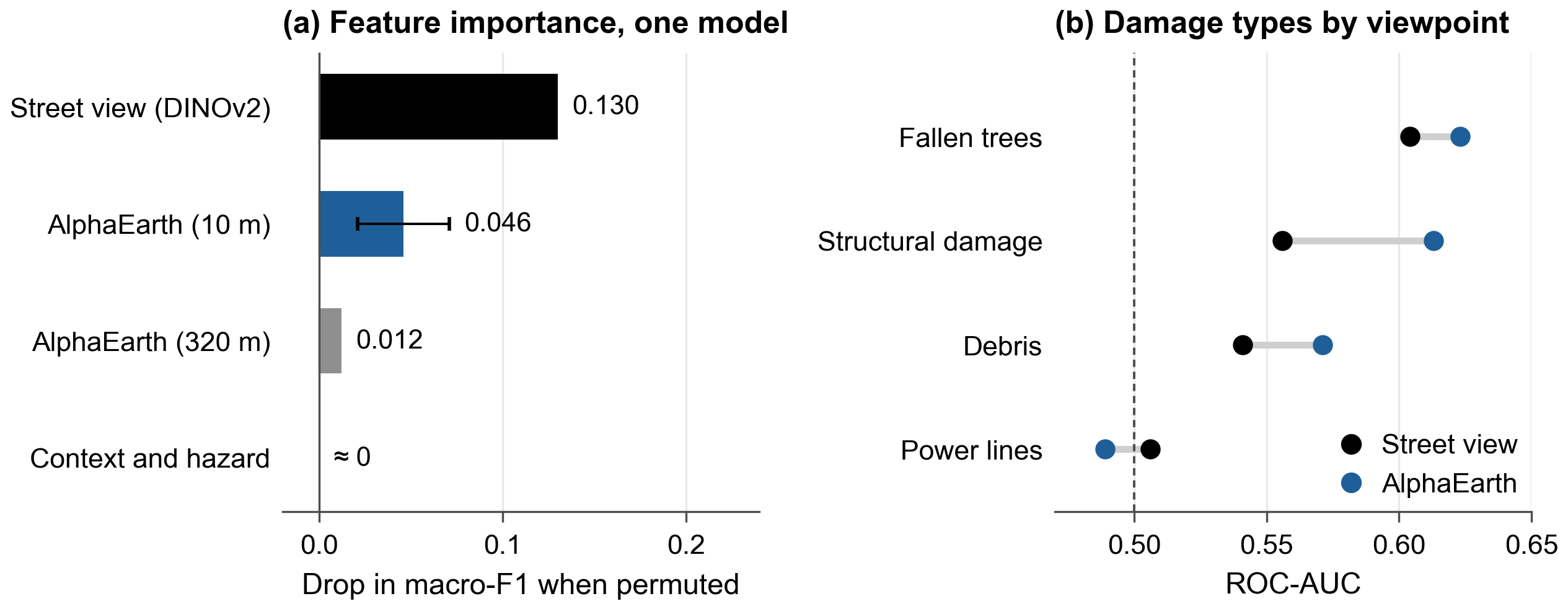}
\caption{Hurricane Milton. (a) Family-wise permutation importance in one model that contains all families: drop in macro-F1 when a family is permuted (error bar, one standard deviation across folds, reported for the 10-m embedding only); AlphaEarth (320 m) is the coarser 2022 version of the embedding described in Appendix A. (b) Out-of-fold ROC-AUC of damage types predicted from pre-disaster street view and from the AlphaEarth embedding; the dashed line marks chance.}\label{fig:3}
\end{figure}

Permutation importance confirms that image and embedding features carry the signal (Fig.~\ref{fig:3}a). In a model that contains all families, permuting the street-view features lowers macro-F1 by 0.130 and the 10-m AlphaEarth features by 0.046, whereas permuting context and hazard features changes it by approximately zero. Context features are predictive on their own (0.546) but redundant given the imagery. The two views also anticipate different damage types (Fig.~\ref{fig:3}b). The embedding outperforms the street view for fallen trees (ROC-AUC 0.623 versus 0.604) and structural damage (0.613 versus 0.556), debris is weakly anticipated from both, and neither view anticipates power-line damage. These values are modest and the labels are weak, so the differences are indicative.

\begin{figure}[!tbp]
\centering
\includegraphics[width=0.72\linewidth]{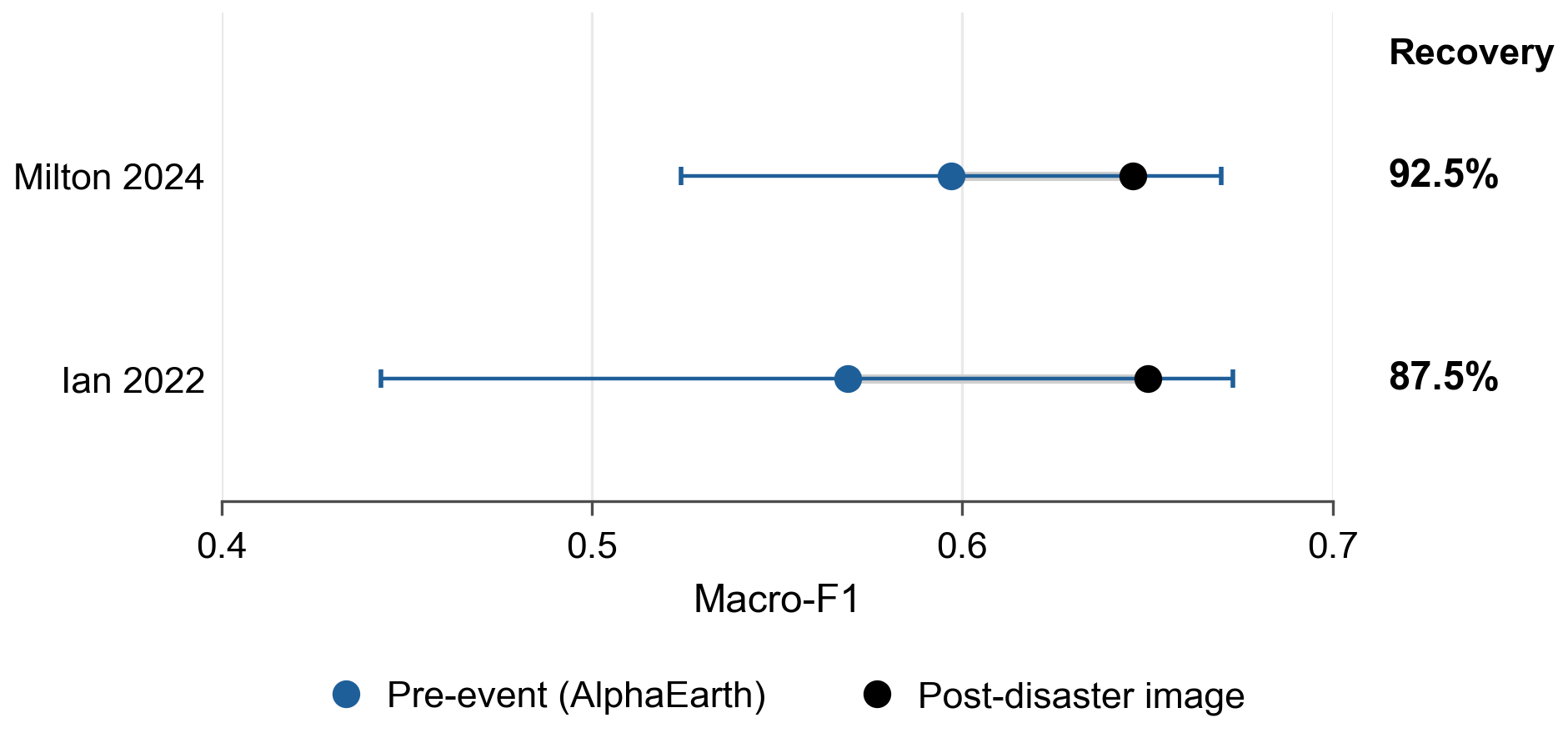}
\caption{Replication on Hurricane Ian: the AlphaEarth model versus each event's post-disaster image model, with the recovery ratio. Error bars show the fold standard deviation (Milton) or the spatial-block bootstrap 95\% confidence interval (Ian).}\label{fig:4}
\end{figure}

Hurricane Ian reproduces the result at county extent (Fig.~\ref{fig:4}). On the published spatial-block split, the AlphaEarth model reaches a macro-F1 of 0.569, or 87.5\% of the post-disaster street-view model (0.650). On the 886 samples with pre-event Mapillary imagery, pre-event feature sets recover 86--93\% of the same-fold oracle (Table~\ref{tab:3}). Two differences from Milton are informative. Forecast features join the embedding in the strongest model, because the hazard field varies across the county. The crowdsourced Mapillary image is the weakest pre-event source, because, unlike Milton's single-contributor panoramas, these images vary in age, viewpoint, and quality. Mapillary coverage under-represents the Severe class, but reweighting to the full label distribution leaves the conclusion unchanged (84--96\% of the oracle).

\begin{table}[!tbp]
\centering\footnotesize\setlength{\tabcolsep}{4pt}
\caption{Ian samples with pre-event Mapillary imagery (n = 886) under five-fold cross-validation grouped by spatial block, with a same-fold post-disaster oracle. Shares are relative to the oracle, before and after reweighting to the full-set label distribution; per-class F1 is pooled out-of-fold. RF, random forest; LR, logistic regression; each row reports the better classifier for that feature set.}\label{tab:3}
\begin{tabular}{@{}
  >{\raggedright\arraybackslash}p{(\linewidth - 10\tabcolsep) * \real{0.2300}}
  >{\raggedright\arraybackslash}p{(\linewidth - 10\tabcolsep) * \real{0.0850}}
  >{\raggedright\arraybackslash}p{(\linewidth - 10\tabcolsep) * \real{0.1850}}
  >{\raggedright\arraybackslash}p{(\linewidth - 10\tabcolsep) * \real{0.1050}}
  >{\raggedright\arraybackslash}p{(\linewidth - 10\tabcolsep) * \real{0.1650}}
  >{\raggedright\arraybackslash}p{(\linewidth - 10\tabcolsep) * \real{0.2300}}@{}}
\toprule
\textbf{Feature set} & \textbf{Model} & \textbf{Macro-F1} & \textbf{Share of oracle} & \textbf{Share (reweighted)} & \textbf{F1 Mild / Moderate / Severe} \\
\midrule
Pre-disaster Mapillary image & RF & 0.520 $\pm$ 0.095 & 86.3\% & 84.0\% & 0.76 / 0.45 / 0.43 \\
AlphaEarth only & LR & 0.539 $\pm$ 0.073 & 89.4\% & 95.8\% & 0.70 / 0.49 / 0.47 \\
All pre-event sources & LR & 0.543 $\pm$ 0.051 & 90.1\% & 91.7\% & 0.73 / 0.47 / 0.48 \\
Hazard + AlphaEarth & RF & 0.562 $\pm$ 0.085 & 93.2\% & 95.7\% & 0.72 / 0.48 / 0.60 \\
Oracle: post-disaster image (DINOv2) & LR & 0.603 $\pm$ 0.059 & 100\% & 100\% & 0.79 / 0.54 / 0.54 \\
\bottomrule
\end{tabular}
\end{table}

\subsection{Stage B: severity conditioning makes scenarios more faithful to predicted damage}\label{sec:5.2}

\begin{figure}[!tbp]
\centering
\includegraphics[width=\linewidth,height=0.5\textheight,keepaspectratio]{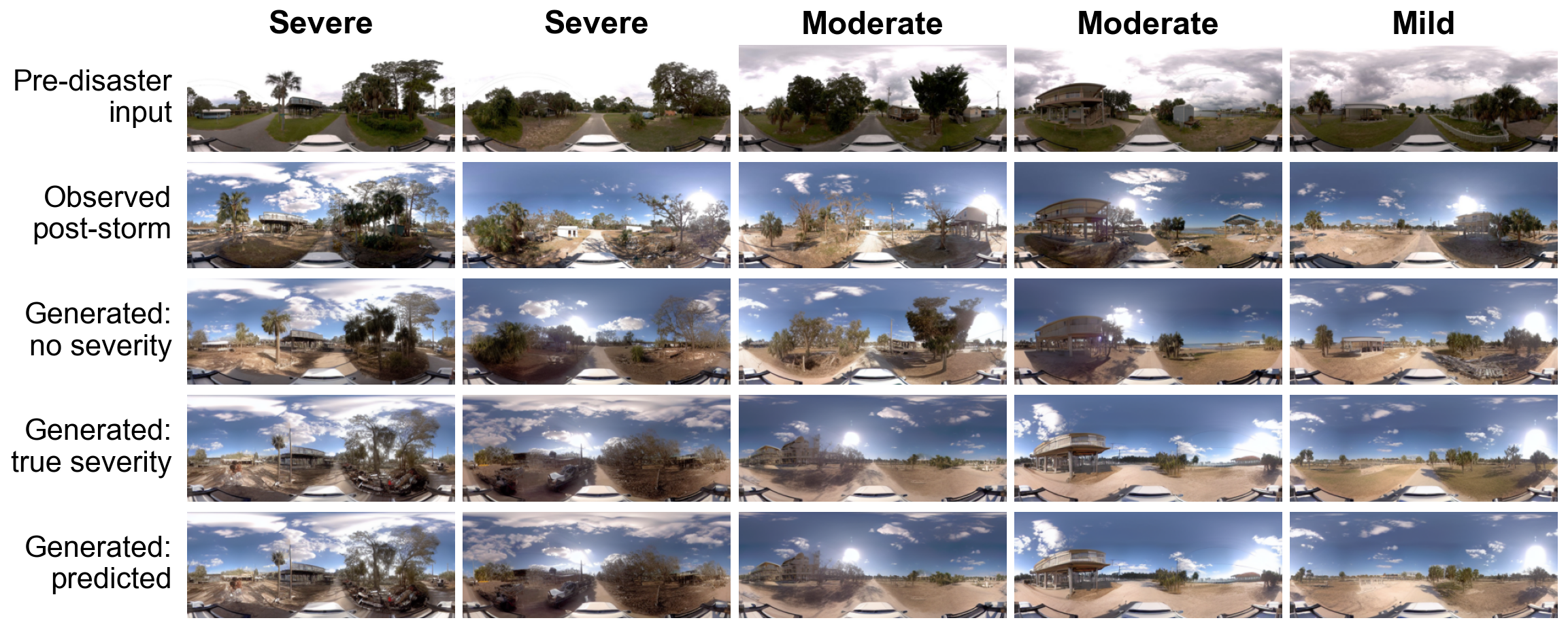}
\caption{Five held-out Horseshoe Beach streets spanning the severity range (columns): pre-disaster input, observed post-storm image, and generations without severity, with true severity, and with predicted severity. The rows without severity and with predicted severity use only pre-event inputs; the true-severity row reads the post-event label. Where the predicted class equals the true class, those two rows show the same image.}\label{fig:5}
\end{figure}

Generated scenes preserve the depicted street (Table~\ref{tab:4}; Fig.~\ref{fig:5}). All generated variants are perceptually closer to the observed post-disaster image (LPIPS 0.37--0.39; SSIM 0.46--0.47) than the pre-disaster image is. They are comparable to the retrieved photograph, but that photograph shows a different place and cannot support place-specific communication.

\begin{table}[!tbp]
\centering\footnotesize\setlength{\tabcolsep}{4pt}
\caption{Generation on the Milton test split (n = 384). Severity consistency is the macro-F1 of the DINOv2 linear classifier applied to each candidate.}\label{tab:4}
\begin{tabular}{@{}
  >{\raggedright\arraybackslash}p{(\linewidth - 6\tabcolsep) * \real{0.5110}}
  >{\raggedright\arraybackslash}p{(\linewidth - 6\tabcolsep) * \real{0.1412}}
  >{\raggedright\arraybackslash}p{(\linewidth - 6\tabcolsep) * \real{0.1281}}
  >{\raggedright\arraybackslash}p{(\linewidth - 6\tabcolsep) * \real{0.2197}}@{}}
\toprule
\textbf{Candidate} & \textbf{LPIPS $\downarrow$} & \textbf{SSIM $\uparrow$} & \textbf{Severity consistency $\uparrow$} \\
\midrule
Copied pre-disaster image (no-change floor) & 0.454 & 0.399 & 0.097 \\
Retrieval neighbor's post-disaster image & 0.393 & 0.442 & 0.516 \\
Generated, unconditioned & 0.369 & 0.467 & 0.313 \\
Generated, predicted severity (street-view predictor) & 0.393 & 0.463 & 0.366 \\
Generated, predicted severity (AlphaEarth predictor) & 0.391 & 0.462 & 0.396 \\
Generated, true severity & 0.392 & 0.461 & 0.483 \\
\bottomrule
\end{tabular}
\end{table}

Without conditioning, the generator under-represents damage. Both classifiers read the unconditioned images at low severity consistency (DINOv2 linear classifier 0.313; ResNet-50 0.289), and the error is directional: the ResNet-50 reads 139 of 207 Moderate and 64 of 112 Severe test samples as Mild. Severity conditioning reduces this bias with little change in place fidelity. Conditioning on true severity raises consistency from 0.313 to 0.483. The deployable pipeline, in which Stage A selects the instruction, reaches 0.366 with the street-view predictor and 0.396 with the AlphaEarth predictor.

These configurations separate two sources of error. The gap between predicted and true conditioning is predictor error, and it narrows with the better predictor. The consistency that stays out of reach under true conditioning reflects the limited expressiveness of three coarse severity instructions. Scenario quality can therefore improve through either the Stage A predictor or a richer conditioning channel.

\subsection{Stage C: learned rankings recover street-level differences that flood zones miss}\label{sec:5.3}

\begin{figure}[!tbp]
\centering
\includegraphics[width=\linewidth,height=0.5\textheight,keepaspectratio]{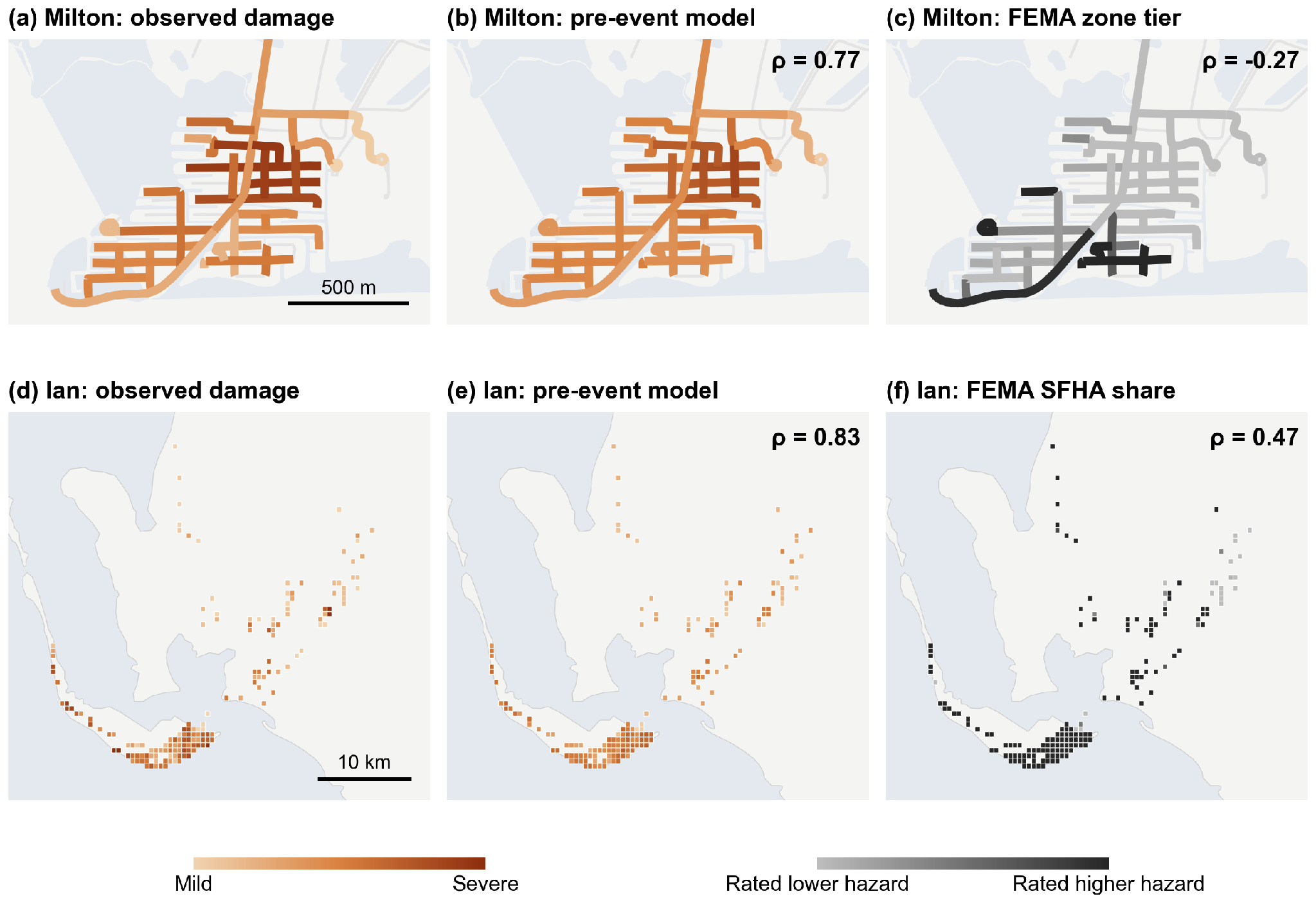}
\caption{Unit-level risk for both hurricanes. (a--c) Horseshoe Beach street segments and (d--f) Lee County 0.005$^{\circ}$ blocks: observed mean severity, out-of-fold expected severity from the pre-event model (AlphaEarth, hazard, and context features for Milton; AlphaEarth and hazard features for Ian), and the FEMA rating (zone tier for Milton; SFHA share for Ian). Spearman $\rho$ against observed severity is given in each panel; darker gray marks a higher FEMA rating.}\label{fig:6}
\end{figure}

Across the 40 evaluable Horseshoe Beach segments, the full pre-event model ranks damage at $\rho$ = 0.79 and recovers eight of the ten most damaged segments (Table~\ref{tab:5}; Fig.~\ref{fig:6}a--c). A variant without street-level input (AlphaEarth, hazard, and context features) reaches $\rho$ = 0.77 (Fig.~\ref{fig:6}b; Table~\ref{tab:6}), so an inspection map can be drafted before any street-view survey. The reference rankings fall well short: low foundation height reaches $\rho$ = 0.47, low elevation $-$0.16, and the FEMA zone tier $-$0.27. With 40 segments, the FEMA correlation is not distinguishable from zero (95\% CI $-$0.57 to 0.06), but its difference from the model (interval 0.55 to 0.89) excludes zero under both the unit bootstrap (0.61 to 1.36) and the spatial block bootstrap (0.39 to 1.39). The flood map therefore does not rank damage within the town.

Longitude and latitude alone also rank the segments well ($\rho$ = 0.80), because damage followed a smooth spatial gradient and most segments have labeled neighbors in the training folds. The other variables contribute where such neighbors are missing. Coordinates lose much of their value when a whole region is held out and carry no meaning in another hurricane, whereas the embedding keeps ranking in both cases (Section~\ref{sec:5.4}).

\begin{table}[!tbp]
\centering\footnotesize\setlength{\tabcolsep}{4pt}
\caption{Street-segment risk ranking against observed mean severity (40 Milton segments with at least five samples). Rows come from the main experiments; Table~\ref{tab:6} re-estimates the AlphaEarth rows under the benchmark protocol of Section~\ref{sec:4.4}, which explains the small differences (0.74 versus 0.75). The SFHA share ties across 39 segments, so its top-k hit rates and Jaccard index depend on tie order and are not interpretable.}\label{tab:5}
\begin{tabular}{@{}
  >{\raggedright\arraybackslash}p{(\linewidth - 8\tabcolsep) * \real{0.4130}}
  >{\raggedright\arraybackslash}p{(\linewidth - 8\tabcolsep) * \real{0.1787}}
  >{\raggedright\arraybackslash}p{(\linewidth - 8\tabcolsep) * \real{0.1230}}
  >{\raggedright\arraybackslash}p{(\linewidth - 8\tabcolsep) * \real{0.1361}}
  >{\raggedright\arraybackslash}p{(\linewidth - 8\tabcolsep) * \real{0.1491}}@{}}
\toprule
\textbf{Ranking method} & \textbf{Spearman $\rho$} & \textbf{Top-5 hit rate} & \textbf{Top-10 hit rate} & \textbf{Top-20\% Jaccard} \\
\midrule
Model: all pre-event sources + AlphaEarth & 0.792 & 0.60 & 0.80 & 0.60 \\
Model: street view + context + hazard & 0.770 & 0.60 & 0.70 & 0.60 \\
Model: AlphaEarth only & 0.739 & 0.60 & 0.70 & 0.60 \\
Heuristic: low foundation height & 0.465 & 0.20 & 0.50 & 0.33 \\
Heuristic: low elevation & $-$0.159 & 0.00 & 0.00 & 0.00 \\
FEMA: share inside SFHA & $-$0.229 & 0.00 & 0.30 & 0.14 \\
FEMA: mean zone tier & $-$0.270 & 0.00 & 0.00 & 0.00 \\
\bottomrule
\end{tabular}
\end{table}

\begin{figure}[!tbp]
\centering
\includegraphics[width=\linewidth,height=0.5\textheight,keepaspectratio]{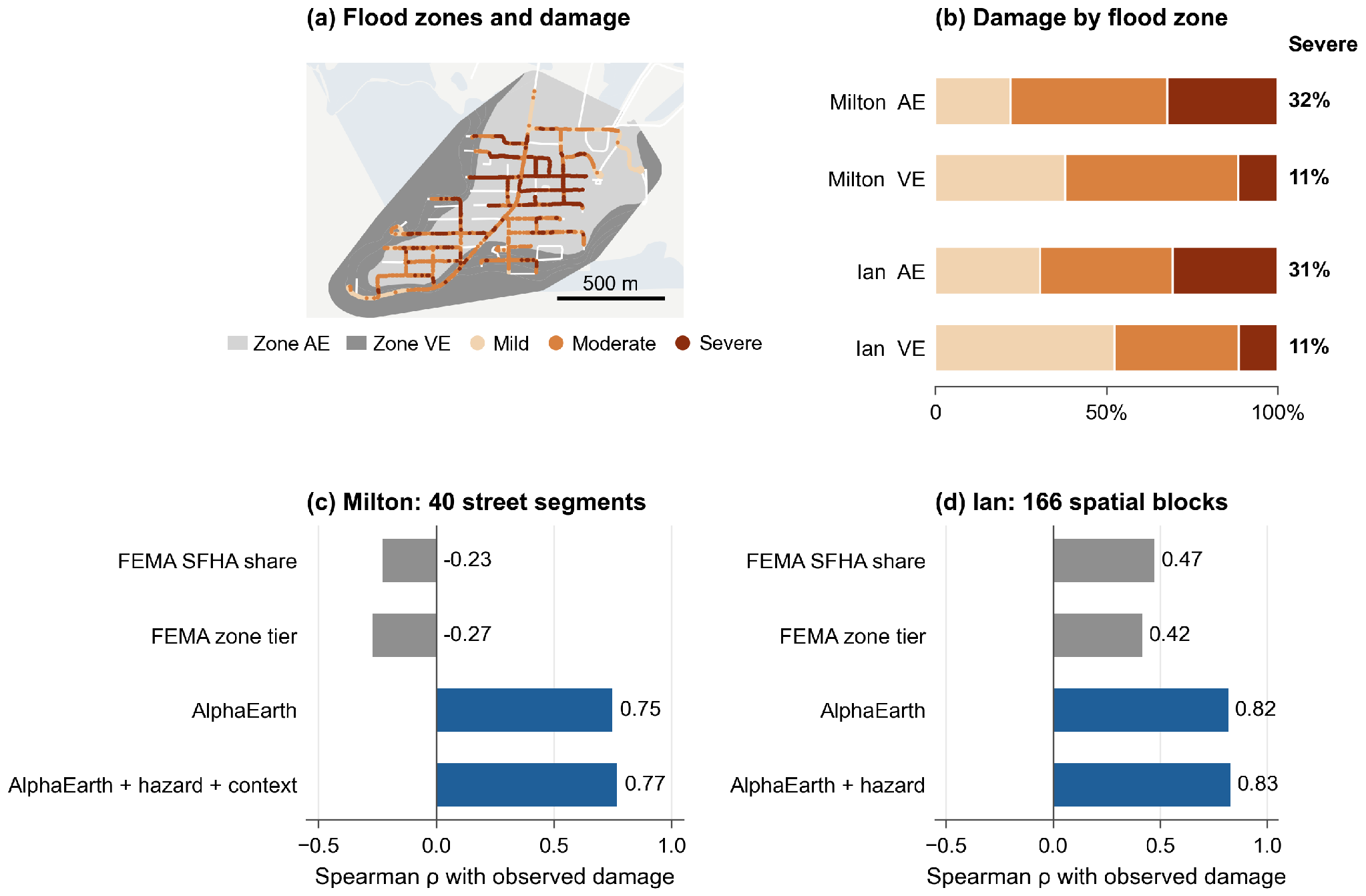}
\caption{FEMA flood zones versus observed damage. (a) Horseshoe Beach samples colored by observed severity over zones AE and VE. (b) Severity composition by zone for both hurricanes; labels give the Severe share. (c, d) Spearman $\rho$ between observed mean severity and rankings from the FEMA map (gray) or pre-event models (blue) for 40 Milton segments and 166 Ian blocks.}\label{fig:7}
\end{figure}

Two limitations of flood zones explain this result (Fig.~\ref{fig:7}). The first is resolution: 99.8\% of sampled points lie inside the SFHA, and 39 of the 40 segments have every sample inside it, so the map gives inspection crews almost nothing to choose between. The second is scope. Streets in the VE coastal high-hazard zone had a mean severity of 0.74 on the 0--2 scale, with 11.5\% of samples rated Severe, whereas the AE interior had a mean of 1.10, with 32.2\% rated Severe. Structures nearest VE samples stand on higher foundations (5.8 ft versus 3.9 ft), and VE streets have no mapped tree canopy, while treefall and debris concentrated in the vegetated interior. A flood map describes surge exposure in a hypothetical 1\% event; it does not describe the vegetation and construction that shaped street-level damage. The pre-event embedding observes the land surface itself, and the learned ranking recovers these differences.

The same limitations appear at county extent, where the flood map has more contrast to offer (Table~\ref{tab:6}). Across Lee County, the Severe share rises from 1.5\% in the X minimal zone to 30.7\% in AE, and the SFHA share ranks the 166 blocks at $\rho$ = 0.47 (95\% CI 0.36 to 0.57). The hazard-plus-AlphaEarth model reaches 0.83 (0.76 to 0.88) and concentrates risk on the barrier islands where damage occurred (Fig.~\ref{fig:6}d--f), with hotspot Jaccard indices of 0.47--0.50 against 0.12--0.14 for the map. VE is again less damaged than AE (11.4\% versus 30.7\% Severe), although Ian's VE zone contains only 44 samples. Adding flood zones to the models changes macro-F1 and $\rho$ by less than 0.01 in either case, so the map adds little to what the pre-event sources already provide.

\begin{table}[!tbp]
\centering\footnotesize\setlength{\tabcolsep}{4pt}
\caption{FEMA flood-zone benchmark: point-level macro-F1 (fold mean $\pm$ SD) and unit-level ranking (Spearman $\rho$; top-20\% hotspot Jaccard). Model rows are re-estimated from AlphaEarth, hazard, and context features (Section~\ref{sec:4.4}); ``+ FEMA'' appends the zone tier and SFHA flag.}\label{tab:6}
\begin{tabular}{@{}
  >{\raggedright\arraybackslash}p{(\linewidth - 8\tabcolsep) * \real{0.2167}}
  >{\raggedright\arraybackslash}p{(\linewidth - 8\tabcolsep) * \real{0.1655}}
  >{\raggedright\arraybackslash}p{(\linewidth - 8\tabcolsep) * \real{0.2261}}
  >{\raggedright\arraybackslash}p{(\linewidth - 8\tabcolsep) * \real{0.1655}}
  >{\raggedright\arraybackslash}p{(\linewidth - 8\tabcolsep) * \real{0.2261}}@{}}
\toprule
\textbf{Feature set or ranking source} & \textbf{Milton macro-F1} & \textbf{Milton segment $\rho$ (Jaccard)} & \textbf{Ian macro-F1} & \textbf{Ian block $\rho$ (Jaccard)} \\
\midrule
FEMA tier + SFHA only & 0.239 $\pm$ 0.065 & $-$0.27 tier / $-$0.23 SFHA (0.00 / 0.14) & 0.251 $\pm$ 0.050 & 0.42 tier / 0.47 SFHA (0.14 / 0.12) \\
Hazard only & 0.305 $\pm$ 0.052 & --- & 0.445 $\pm$ 0.024 & 0.60 (0.38) \\
AlphaEarth only & 0.590 $\pm$ 0.075 & 0.75 (0.78) & 0.534 $\pm$ 0.026 & 0.82 (0.47) \\
AlphaEarth + FEMA & 0.588 $\pm$ 0.075 & 0.75 (0.78) & 0.536 $\pm$ 0.027 & 0.82 (0.50) \\
Best model (Milton: + hazard + context; Ian: + hazard) & 0.603 $\pm$ 0.083 & 0.77 (0.78) & 0.535 $\pm$ 0.024 & 0.83 (0.47) \\
Best model + FEMA & 0.601 $\pm$ 0.080 & 0.77 (0.78) & 0.540 $\pm$ 0.021 & 0.83 (0.50) \\
\bottomrule
\end{tabular}
\end{table}

\subsection{Damage rankings carry over to new areas and hurricanes; damage classes need a few local labels}\label{sec:5.4}

The results above apply to streets near surveyed streets. This section asks what remains when the model moves to an unsurveyed area or to another hurricane.

\begin{table}[!tbp]
\centering\footnotesize\setlength{\tabcolsep}{4pt}
\caption{Performance in new areas and for a new hurricane, with AlphaEarth features (random forest unless noted). Unit-grouped: five folds grouped by segment (Milton) or block (Ian). Region-blocked: five contiguous regions of whole units with a 60-m buffer. Cross-hurricane: trained on the other hurricane with no label from the target hurricane (logistic regression / random forest). Macro-F1 is the fold mean $\pm$ SD, or a single value for transfer; $\rho$ is the Spearman correlation between predicted and observed mean severity over 40 segments or 166 blocks. The 2022 row uses the embedding of the year before Hurricane Idalia; the other Milton rows use 2023.}\label{tab:7}
\begin{tabular}{@{}
  >{\raggedright\arraybackslash}p{(\linewidth - 8\tabcolsep) * \real{0.2167}}
  >{\raggedright\arraybackslash}p{(\linewidth - 8\tabcolsep) * \real{0.1655}}
  >{\raggedright\arraybackslash}p{(\linewidth - 8\tabcolsep) * \real{0.2261}}
  >{\raggedright\arraybackslash}p{(\linewidth - 8\tabcolsep) * \real{0.1655}}
  >{\raggedright\arraybackslash}p{(\linewidth - 8\tabcolsep) * \real{0.2261}}@{}}
\toprule
\textbf{Validation design and features} & \textbf{Milton macro-F1} & \textbf{Milton segment $\rho$} & \textbf{Ian macro-F1} & \textbf{Ian block $\rho$} \\
\midrule
Unit-grouped: coordinates only & 0.515 $\pm$ 0.085 & 0.80 & 0.522 $\pm$ 0.038 & 0.78 \\
Unit-grouped: AlphaEarth only & 0.590 $\pm$ 0.075 & 0.75 & 0.534 $\pm$ 0.024 & 0.82 \\
Unit-grouped: AlphaEarth 2022 only (before Idalia) & 0.580 $\pm$ 0.091 & 0.80 & --- & --- \\
Region-blocked: coordinates only & 0.216 $\pm$ 0.110 & 0.14 & 0.235 $\pm$ 0.040 & 0.46 \\
Region-blocked: AlphaEarth only & 0.402 $\pm$ 0.046 & 0.61 & 0.410 $\pm$ 0.032 & 0.64 \\
Cross-hurricane: AlphaEarth trained on the other hurricane (LR / RF) & 0.174 / 0.312 & 0.72 / 0.70 & 0.206 / 0.181 & 0.37 / 0.65 \\
\bottomrule
\end{tabular}
\end{table}

\textbf{New areas.} When whole regions are held out, coordinates lose much of their predictive value ($\rho$ = 0.14 for Milton and 0.46 for Ian), whereas the AlphaEarth embedding still ranks units at $\rho$ = 0.61 and 0.64 (Table~\ref{tab:7}). Under the spatial block bootstrap, the embedding's interval is 0.19 to 0.84 for Milton and 0.44 to 0.78 for Ian, and its advantage over coordinates excludes zero for Ian (0.01 to 0.47) but not for the smaller Milton case ($-$0.17 to 1.18). The embedding thus carries ranking signal beyond location, and its performance is lower than near surveyed streets ($\rho$ = 0.75 and 0.82).

\textbf{A new hurricane without labels.} Rankings transfer. A model trained only on Ian ranks the 40 Milton segments at $\rho$ = 0.70--0.72, close to the 0.75 of a model trained on Milton itself and far above the flood map ($-$0.27). In the reverse direction, a model trained on one 1.4-km town ranks the blocks of Lee County at $\rho$ = 0.65 with a random forest, above the flood map (0.47), although only at 0.37 with logistic regression. Damage classes do not transfer directly: macro-F1 falls to 0.17--0.31, because the class boundaries learned on one hurricane do not match those of the other. The order of streets is thus the part of the prediction that is available before landfall without new labels.

\textbf{A new hurricane with a few labels.} A small number of inspected units recovers much of the lost class accuracy (Table~\ref{tab:8}). With five inspected units (a median of about 300 labeled street views for Milton and 100 for Ian), keeping the transferred ranking and matching the class shares of those units raises macro-F1 from 0.32 to 0.46 for Milton and from 0.18 to 0.44 for Ian, where the lower values are the source model's own class assignments on the same test units. For comparison, models trained on four fifths of the target hurricane reach 0.59 and 0.53 (Table~\ref{tab:7}). The five-unit result is better than training on the same five units alone (0.35 and 0.40), in 18 of 20 draws for Milton and 14 of 20 for Ian, and the transferred ranking is also more reliable than the local one ($\rho$ = 0.72 versus 0.44, and 0.63 versus 0.51). With 10 units the approaches are similar, and with 20 units a model trained on local labels is better. An earlier hurricane is therefore most useful at the start of a response, when few or no labels exist, and local labels take over as inspection proceeds.

\begin{table}[!tbp]
\centering\footnotesize\setlength{\tabcolsep}{3pt}
\caption{Transfer to a new hurricane with 0 to 20 inspected units (AlphaEarth features, random forest; mean over 20 random draws). Labeled samples is the median number in the inspected units. Ranking transferred: the ranking of the model trained on the other hurricane, with classes assigned by the class shares of the inspected units (class assignment without labels in the 0 row). Both: retrained on both hurricanes. Local: trained on the inspected units only. Test units differ between rows, because inspected units and their 60-m surroundings are removed. Standard deviations across draws are given in Appendix D.}\label{tab:8}
\begin{tabular}{@{}
  >{\raggedright\arraybackslash}p{(\linewidth - 16\tabcolsep) * \real{0.0960}}
  >{\raggedright\arraybackslash}p{(\linewidth - 16\tabcolsep) * \real{0.1356}}
  >{\raggedright\arraybackslash}p{(\linewidth - 16\tabcolsep) * \real{0.1243}}
  >{\raggedright\arraybackslash}p{(\linewidth - 16\tabcolsep) * \real{0.1525}}
  >{\raggedright\arraybackslash}p{(\linewidth - 16\tabcolsep) * \real{0.0791}}
  >{\raggedright\arraybackslash}p{(\linewidth - 16\tabcolsep) * \real{0.0847}}
  >{\raggedright\arraybackslash}p{(\linewidth - 16\tabcolsep) * \real{0.1525}}
  >{\raggedright\arraybackslash}p{(\linewidth - 16\tabcolsep) * \real{0.0904}}
  >{\raggedright\arraybackslash}p{(\linewidth - 16\tabcolsep) * \real{0.0847}}@{}}
\toprule
\textbf{Target} & \textbf{Inspected units} & \textbf{Labeled samples} & \textbf{F1: ranking transferred} & \textbf{F1: both} & \textbf{F1: local} & \textbf{$\rho$: ranking transferred} & \textbf{$\rho$: both} & \textbf{$\rho$: local} \\
\midrule
Milton & 0 & 0 & 0.31 & --- & --- & 0.70 & --- & --- \\
Milton & 2 & 129 & 0.42 & 0.35 & 0.31 & 0.73 & 0.46 & 0.22 \\
Milton & 5 & 300 & 0.46 & 0.38 & 0.35 & 0.72 & 0.56 & 0.44 \\
Milton & 10 & 604 & 0.45 & 0.49 & 0.48 & 0.65 & 0.65 & 0.63 \\
Milton & 20 & 1,332 & 0.44 & 0.56 & 0.55 & 0.56 & 0.71 & 0.73 \\
\midrule
Ian & 0 & 0 & 0.18 & --- & --- & 0.65 & --- & --- \\
Ian & 2 & 24 & 0.39 & 0.30 & 0.28 & 0.63 & 0.41 & 0.23 \\
Ian & 5 & 103 & 0.44 & 0.39 & 0.40 & 0.63 & 0.59 & 0.51 \\
Ian & 10 & 272 & 0.45 & 0.43 & 0.44 & 0.63 & 0.66 & 0.64 \\
Ian & 20 & 481 & 0.45 & 0.48 & 0.48 & 0.63 & 0.72 & 0.71 \\
\bottomrule
\end{tabular}
\end{table}

\section{Discussion}\label{sec:6}

\subsection{Much street-level damage is predictable before landfall}\label{sec:6.1}

For both hurricanes, information that exists before landfall recovers most of what an observer of the outcome can discriminate: 93\% of the post-disaster oracle for Milton and 86--93\% for Ian. The oracle is bounded by the ambiguity of the labels, since three-level severity judgments of a 360$^{\circ}$ scene often fall between Mild and Moderate, so the share recovered is more informative than the absolute macro-F1. The predictions also hold at the level where preparedness needs them, the inspection unit, with $\rho$ = 0.79 and 0.83 near surveyed streets and 0.61--0.64 in regions without any survey.

The most consequential finding concerns the source of the signal. An annual satellite embedding, which requires no field collection, predicts street-level damage at least as well as a photograph of the street. One plausible explanation is that it integrates a year of multi-sensor observation of vegetation structure, impervious surface, and surface moisture, properties related to treefall and surge exposure that a single photograph cannot capture. A coastal community could therefore draft a first-pass inspection map before any street-view survey.

\subsection{Transferability and the need for new labels}\label{sec:6.2}

A framework that needed a fully labeled dataset for every storm would have little value for preparedness. Our results indicate that most of its use for inspection planning is available with far fewer labels. Before landfall, a model trained on a past hurricane can already rank streets, which is the output that inspection planning uses. After landfall, labels from about five inspected units calibrate the damage classes, a workload that a first inspection round produces anyway. The cost of applying the framework to a new hurricane is then the pre-event embedding, which is available globally, and a small set of local labels instead of a new training dataset.

Two aspects of the evidence bound this conclusion. It rests on two Florida hurricanes, and the reverse transfer, from one town to a county, depends on the classifier. Training on several hurricanes would test whether the ranking becomes more stable and whether class boundaries can be shared without local labels.

\subsection{Complementary viewpoints and the scale of pre-event signals}\label{sec:6.3}

The embedding does not make the street view redundant. The overhead view is better for damage driven by landscape-scale exposure, such as treefall and structural damage, whereas the street view contributes most to overall severity in the combined model (Fig.~\ref{fig:3}a) and provides the canvas on which scenarios are generated. This mirrors post-event findings that satellite and street views carry complementary evidence \citep{li2025,yang2026disagree}. The value of street views depends on how they were collected: single-contributor panoramas were informative for Milton, whereas heterogeneous crowdsourced images were the weakest source for Ian.

Forecasts and flood zones follow a different pattern: they carry no discriminative signal within Horseshoe Beach but become informative across Lee County. Both describe hazard at a scale that determines whether, and how severely, a community is threatened. Within a small community their values barely vary, and differences in damage come from what is visible from the ground and from above. We interpret this as a potential extent effect, related to the scale component of the modifiable areal unit problem \citep{openshaw1984}, although the two events also differ in storm, label source, and aggregation unit. Studies that compare pre-event predictors should therefore report the extent of analysis relative to the hazard field, and local risk maps should combine event-level forecasts with rankings within the community.

\subsection{From prediction to preparedness}\label{sec:6.4}

Emergency managers already have flood maps, so a new risk product must offer something the maps lack. Learned rankings do so on the two points where flood zones are limited. Flood zones assign nearly every street of a low-lying coastal town to the same class, and the rankings separate those streets. Flood zones encode one hazard process, and the rankings reflect the combined effect of surge, wind, treefall, debris, and construction. In both hurricanes, zone VE, where elevated construction is required, was less damaged than the AE interior, although the segment-level contrast for Milton is not significant and Ian's VE sample is small. A crew that followed the zones would have started with the better-protected streets. The rankings do not replace the map's regulatory role. They add the within-zone detail that inspection planning needs.

A tiered deployment follows. Embeddings provide regional triage, pre-event street imagery adds local evidence and the canvas for scenarios where it exists, and forecasts set the event-level scenario. Generated images also need care, because showing residents damage on their own street carries risks of alarm, complacency, and out-of-context misuse \citep{sheppard2005,morss2016}. Operational use should label scenarios persistently as simulated, display predicted severity with its uncertainty, show contrasting scenarios rather than a single outcome, and involve emergency managers in designing the interface.

\subsection{Limitations}\label{sec:6.5}

Several limitations qualify the findings. First, the Milton labels compare October 2024 with August 2023 and therefore include damage from Hurricanes Idalia and Helene; the case tests whether pre-event information anticipates the street condition found after a landfall, not the increment caused by one storm. Second, the evidence covers two Florida hurricanes, and the full framework, including generation, was evaluated only on Milton. Third, the Ian evaluation relies on a fixed test split that spans six blocks and on the 21.7\% of samples with Mapillary imagery. Fourth, the pre-disaster panoramas predate Milton's landfall by about a year and the Ian embedding predates landfall by 9 to 21 months, so seasonal and built-environment change may affect predictions. Fifth, both experiments are hindcasts, severity labels are human judgments, and damage-type labels derive from keyword rules. Finally, generation is conditioned on three coarse severity instructions and is evaluated by classifiers; conditioning on damage type or surge depth and evaluation by emergency managers are natural extensions.

\section{Conclusion}\label{sec:7}

This study developed a GeoAI framework that uses pre-disaster information to predict street-level hurricane damage, visualize it as post-disaster scenarios, and map it for preparedness, and evaluated it on Hurricanes Milton and Ian. The strongest pre-event models achieved 86--93\% of the macro-F1 of models that see the post-disaster image, with the 10-m AlphaEarth embedding the strongest single source. Their rankings matched observed damage far more closely than FEMA flood zones, which did not separate streets within Horseshoe Beach and ranked blocks only weakly across Lee County. Severity-conditioned generation complemented these rankings with images of familiar streets whose fidelity improves with the predictor.

The framework also carries over to new settings. Rankings held in regions without surveyed streets, and a model trained on one hurricane ranked the streets of another without new labels, while labels from five inspected units raised the macro-F1 of the damage classes to 0.44--0.46. These findings support anticipating and communicating local hurricane impacts before landfall and updating the predictions as the first inspections arrive. Future research will extend the training data to more hurricanes and coastal regions, improve scenario fidelity, and evaluate the maps and visualizations with emergency managers.

\section*{Data and Code Availability}

The code, the tracked reference data (severity labels, NHC products, context features, AlphaEarth embeddings, and FEMA benchmark tables), and the result tables are available at \url{https://github.com/rayford295/PrepStreet}. Raw street-view imagery is not redistributed; the Milton imagery is described in \citet{yang2025hyperlocal} and the Ian samples in \citet{li2025}.

\section*{Acknowledgements}

This research is based on work supported by the U.S. National Science Foundation (Award No. 2318206) and the Gulf Research Program (GRP) of the National Academies of Sciences, Engineering, and Medicine (SCON-10000653 and SCON-10001536).

\clearpage
\setcounter{table}{0}\renewcommand{\thetable}{A\arabic{table}}\renewcommand{\theHtable}{A\arabic{table}}

\section*{Appendix A. Data Details}

\textbf{Severity annotation.} Labels follow the protocol of \citet{yang2025hyperlocal}. Mild denotes a clean scene with at most minor disruption and negligible economic loss; Moderate denotes more pronounced treefall, some building debris, or standing water; and Severe denotes extensive treefall, flooded roads, or significant building debris indicating substantial property loss. In the original 2,249 pairs, four annotators labeled the full set independently and resolved disagreements in consensus sessions; the 307 pairs added in the extension were labeled with the same class definitions. Annotators also wrote a free-text description of the objects and damage visible in each pair. A label audit matched all 2,556 records to the location metadata without conflict. All panoramas (1024 $\times$ 512 pixels) were captured by a single Mapillary contributor, Site Tour 360.

\textbf{Mapillary matching for Ian.} We searched for images captured within 50 m of each CVIAN sample before landfall on 28 September 2022 and scored candidates by distance, heading difference, and image age. The 886 matches have a median distance of 4.97 m and a median heading difference of 1.73$^{\circ}$, so each matched pair shows nearly the same scene.

\textbf{NHC forecasts.} The Milton record comprises 23 advisory cycles of forecast tracks and cones, wind radii (34, 50, and 64 kt), 24 cycles of 5-km wind-speed probability grids, per-advisory Potential Storm Surge Flooding rasters, and peak-surge statements parsed from public advisories. The Ian record was built with the same procedures. From these products we derived the distance to the forecast track, coverage by the cone and wind radii, wind-speed probabilities, peak-surge aggregates, and point-sampled surge inundation categories. Post-event best tracks were retained for evaluation only.

\textbf{Geospatial context.} Context comprises National Structure Inventory attributes of the nearest structure and of structures within 50 m \citep[occupancy, foundation height, ground elevation, stories, and value;][]{usace2024}, USGS 3DEP elevation \citep{usgs2023}, NLCD 2023 tree canopy, impervious fraction, and land cover \citep{usgs2024}, and distances to coastline, water, and major roads from OpenStreetMap. For Ian, the land-cover layers come from the 2023 release and enter only the all-source model of Table~\ref{tab:3}.

\textbf{AlphaEarth embeddings.} The 30-m neighborhood radius was fixed before analysis to span the street and adjacent lots visible in a panorama. Because it is centered on the sampling point rather than on a pixel, it separates points that share a pixel: Milton's 2,556 samples map to 908 distinct pixels but 1,891 distinct neighborhood vectors. Extraction was restricted to pre-event years, since the 2024 composite integrates post-landfall observations. As a granularity control, we also used 2022 AlphaEarth vectors averaged over 320-m chips (the CONUS AEF 2022 collection of the LGND embeddings API). Only 12 chips cover the Milton samples, so this version behaves partly as a coarse location code.

\begin{table}[!tbp]
\centering\footnotesize\setlength{\tabcolsep}{4pt}
\caption{Use of each data source in training, inference, and evaluation.}\label{tab:A1}
\begin{tabular}{@{}
  >{\raggedright\arraybackslash}p{(\linewidth - 6\tabcolsep) * \real{0.2611}}
  >{\raggedright\arraybackslash}p{(\linewidth - 6\tabcolsep) * \real{0.2418}}
  >{\raggedright\arraybackslash}p{(\linewidth - 6\tabcolsep) * \real{0.2548}}
  >{\raggedright\arraybackslash}p{(\linewidth - 6\tabcolsep) * \real{0.2423}}@{}}
\toprule
\textbf{Data} & \textbf{Training} & \textbf{Inference} & \textbf{Evaluation} \\
\midrule
Pre-disaster street view; AlphaEarth (pre-event years); NHC forecasts; context & Input & Input & --- \\
FEMA flood zones & Augmentation test only & Augmentation test only & Ranking benchmark \\
Post-disaster street view & Generation target & Not used & Ground truth \\
Severity labels and scene descriptions & Supervision & Not used & Ground truth \\
Post-event best track & Excluded & Excluded & Evaluation only \\
\bottomrule
\end{tabular}
\end{table}

\section*{Appendix B. Forecast Lead Time}

The hazard features in the main experiments pool the full advisory archive of each storm, which begins 105 h before landfall for Milton and 130 h for Ian and includes some advisories issued after landfall. To measure sensitivity to lead time, we rebuilt the track, cone, wind-radii, and wind-speed-probability features from the advisories issued at least 0, 24, 48, 72, or 96 h before landfall (00:30 UTC on 10 October 2024 for Milton; 19:05 UTC on 28 September 2022 for Ian) and repeated the benchmark protocol of Section~\ref{sec:4.4}.

\begin{table}[!tbp]
\centering\scriptsize\setlength{\tabcolsep}{3pt}
\caption{Sensitivity to forecast lead time under unit-grouped cross-validation. Advisories, including intermediate ones, are counted by issue time. Each cell gives macro-F1 / Spearman $\rho$ of the unit ranking for the better of the two classifiers. The rebuilt features omit a few auxiliary columns of the archived set, so the full-archive row differs from Table~\ref{tab:6} by less than 0.01 in macro-F1.}\label{tab:A2}
\begin{tabular}{@{}
  >{\raggedright\arraybackslash}p{(\linewidth - 12\tabcolsep) * \real{0.1602}}
  >{\raggedright\arraybackslash}p{(\linewidth - 12\tabcolsep) * \real{0.1326}}
  >{\raggedright\arraybackslash}p{(\linewidth - 12\tabcolsep) * \real{0.1381}}
  >{\raggedright\arraybackslash}p{(\linewidth - 12\tabcolsep) * \real{0.1492}}
  >{\raggedright\arraybackslash}p{(\linewidth - 12\tabcolsep) * \real{0.1326}}
  >{\raggedright\arraybackslash}p{(\linewidth - 12\tabcolsep) * \real{0.1381}}
  >{\raggedright\arraybackslash}p{(\linewidth - 12\tabcolsep) * \real{0.1492}}@{}}
\toprule
\textbf{Advisories used} & \textbf{Milton: advisories} & \textbf{Milton: hazard only} & \textbf{Milton: hazard + AlphaEarth} & \textbf{Ian: advisories} & \textbf{Ian: hazard only} & \textbf{Ian: hazard + AlphaEarth} \\
\midrule
Full archive & 41 & 0.311 / $-$0.20 & 0.586 / 0.76 & 68 & 0.441 / 0.60 & 0.531 / 0.82 \\
Before landfall & 34 & 0.311 / $-$0.20 & 0.586 / 0.76 & 44 & 0.441 / 0.59 & 0.541 / 0.83 \\
$\geq$ 24 h before & 26 & 0.311 / $-$0.20 & 0.586 / 0.76 & 34 & 0.435 / 0.54 & 0.537 / 0.83 \\
$\geq$ 48 h before & 18 & 0.311 / $-$0.20 & 0.586 / 0.76 & 26 & 0.438 / 0.57 & 0.546 / 0.83 \\
$\geq$ 72 h before & 10 & 0.311 / $-$0.20 & 0.586 / 0.76 & 18 & 0.410 / 0.47 & 0.541 / 0.82 \\
$\geq$ 96 h before & 2 & 0.348 / 0.15 & 0.585 / 0.75 & 10 & 0.403 / 0.45 & 0.543 / 0.82 \\
No forecast (AlphaEarth only) & --- & --- & 0.590 / 0.75 & --- & --- & 0.534 / 0.82 \\
\bottomrule
\end{tabular}
\end{table}

Three results follow. Advisories issued after landfall do not drive the findings: with pre-landfall advisories only, the combined Ian model reaches 0.541 and $\rho$ = 0.83, against 0.531 and 0.82 with the full archive. On the 886 matched samples of Table~\ref{tab:3}, the hazard-plus-AlphaEarth model reaches a macro-F1 of 0.564 with pre-landfall advisories and 0.559 with those issued at least 24 h ahead, against the reported 0.562. Lead time matters for forecasts used alone: across Lee County, their ranking falls from $\rho$ = 0.59 at landfall to 0.45 at 96 h, as the track and wind field become less certain. It matters little once the embedding is included, because the combined ranking stays at 0.82--0.83 up to 96 h. Within Horseshoe Beach, distance to the forecast track is the only rebuilt feature that varies at any lead time, and forecasts carry almost no signal throughout.

\section*{Appendix C. Model and Validation Details}

\textbf{Classifiers.} Random forests use 400 trees, a minimum leaf size of three, and class-balanced subsampling; logistic regression uses an L2 penalty and balanced class weights. The benchmark and transfer experiments of Sections~\ref{sec:5.3} and~\ref{sec:5.4} use 300 to 500 trees and a minimum leaf size of two. No hyperparameter was tuned on test folds. Panoramas were resized to 224 $\times$ 448 pixels for DINOv2 to preserve their aspect ratio. The feature-set tables report the better of the two classifiers by fold-mean macro-F1 where stated. The benchmark model rows of Table~\ref{tab:6} differ from the corresponding main results by less than 0.01 macro-F1.

\textbf{Weak damage-type labels.} Negation-aware keyword rules applied to the scene descriptions give seven categories: fallen trees, structural damage, debris, power infrastructure, flooding, road blockage, and accessibility. Categories with fewer than five positive OOF samples were not evaluated, and flooding and road blockage were too rare to interpret.

\textbf{Image generation.} InstructPix2Pix, built on Stable Diffusion 1.5 \citep{rombach2022}, was fine-tuned at 512 $\times$ 256 pixels for 12,000 steps, with the instruction withheld on 5\% of steps. Images were sampled with 30 denoising steps, a text guidance scale of 6.0, an image guidance scale of 1.6, and one fixed seed. Stage B uses a fixed segment-level split (1,789 training, 383 validation, and 384 test samples).

\textbf{Ian fixed split.} Logistic regression is reported on CVIAN's published split because random forests overfit the external training set. Confidence intervals come from 2,000 bootstrap resamples \citep{efron1993}. The AlphaEarth model's interval is 0.520--0.614 over samples and 0.443--0.673 over spatial blocks; the latter is wide because the test split spans only six blocks.

\textbf{Region-blocked validation.} Regions were formed by k-means clustering of unit centroids. The 60-m buffer is twice the 30-m radius of the neighborhood embedding, so training and test neighborhoods do not overlap.

\section*{Appendix D. Additional Results}

\textbf{Components of the embedding.} Under the re-estimation protocol of Section~\ref{sec:4.4}, the AlphaEarth point vector alone reaches a macro-F1 of 0.577 on Milton, the 30-m neighborhood mean 0.570, and both together 0.590. Resolution matters: alone, the 320-m version reaches 0.478, against 0.597 for the 10-m embedding, and permuting it in the combined model lowers macro-F1 by 0.012.

\textbf{Embedding year.} The 2023 composite includes four months of observations after Hurricane Idalia, whose damage the Milton labels partly record. The 2022 composite, which predates all three storms, gives nearly the same result: a macro-F1 of 0.580 $\pm$ 0.091 and $\rho$ = 0.80, against 0.590 $\pm$ 0.075 and $\rho$ = 0.75 for 2023 (Table~\ref{tab:7}). It was sampled from the public Cloud-Optimized GeoTIFF release of the same embeddings (\url{https://source.coop/tge-labs/aef}), and resampling the 2023 composite from that release reproduced the main result.

\textbf{Forecast variables within Horseshoe Beach.} Of the forecast-time hazard variables, only distance to the forecast track varies across the town, spanning 0.7 km of a 168-km distance. The surge rasters place 97\% of the town in one inundation class, and adding them changes macro-F1 by less than one point for every feature set.

\textbf{Mapillary subset for Ian.} The ordering of Table~\ref{tab:3} holds on the 651 highest-quality matches (oracle 0.679; hazard + AlphaEarth 0.629, or 92.6\%). Mapillary coverage under-represents the Severe class by 18.8 percentage points (9.7\% versus 28.5\% in the full dataset). On the 74 blocks of this subset, pre-event models rank at $\rho$ = 0.70--0.77, close to the same-fold oracle (0.78--0.79), whereas the flood map reaches 0.27--0.35.

\textbf{Variation across regions and transfer directions.} Within the held-out regions, the embedding's $\rho$ ranges from 0.13 to 0.90 for Milton and from 0.37 to 0.82 for Ian. In cross-hurricane transfer without labels, logistic regression trained on Ian labels 2,485 of the 2,556 Milton samples Severe, and the random forest trained on Milton labels all 4,078 Ian samples Moderate. The class shares of the two events are similar (26/47/28\% and 34/37/29\%), so label prevalence does not explain the mismatch; the events also differ in storm, label source, imagery, region, and embedding year. Across the 20 draws with five inspected units, the standard deviation of macro-F1 for the transferred ranking is 0.046 for Milton and 0.024 for Ian, against 0.073 and 0.061 for models trained on the inspected units alone.

\end{document}